\documentclass[letterpaper,10pt,journal,twoside]{IEEEtran}

\IEEEoverridecommandlockouts

\usepackage{graphicx}
\graphicspath{{figs/}}
\usepackage{amsmath}
\usepackage{amssymb}
\usepackage{algorithm}
\usepackage{algpseudocode}
\usepackage{times}
\usepackage{booktabs}
\usepackage{siunitx}
\usepackage{stfloats}
\usepackage{url}
\usepackage{multirow}
\usepackage{pifont}
\usepackage{xcolor}

\newcommand{\cmark}{\textcolor{green}{\ding{51}}}
\newcommand{\xmark}{\textcolor{red}{\ding{55}}}

\newcommand{\figref}[1]{Fig.~\ref{#1}}
\newcommand{\tabref}[1]{Table~\ref{#1}}

\usepackage{etoolbox}

\newcommand{\sourceblock}[1]{#1}

\makeatletter
\newcommand{\citeauthoralt}[1]{%
  \begingroup
  \def\cite{\@empty}
  \settowidth{\@tempdima}{\cite{#1}}
  \expandafter\ifx\csname b@#1\endcsname\relax
    \textbf{?}
  \else
    \expandafter\expandafter\expandafter\@extractauthor\csname b@#1\endcsname\@nil
  \fi
  \endgroup
}
\def\@extractauthor#1#2\@nil{#1}
\makeatother
\newcommand{\citeet}[2]{#1~et al.~\cite{#2}}

\newcommand{\secref}[1]{Section~\ref{#1}}

\relax
\title{MANTA: A Rideable Mobile Manipulator\\ Equipped with a Hyper-Redundant Tail Shared for \\ Manipulation, Transport, and Mobility Assistance}

\author{Ryota~Ishikawa$^{1}$, Keitaro~Murakami$^{1}$, Masanori~Konishi$^{1}$, Jin~Hirai$^{1}$, \\
Takuma~Hiraoka$^{1}$, Toma~Arimura$^{1}$, Kunio~Kojima$^{1}$, and Kei~Okada$^{1}$%
\thanks{Manuscript received: July 15, 2026; Revised: September 27, 2026; Accepted: October 19, 2026.}%
\thanks{This paper was recommended for publication by Editor Xiang Li upon evaluation of the Associate Editor and Reviewers' comments.}%
\thanks{$^{1}$The authors are with Graduate School of Information Science and Technology, The University of Tokyo, 7-3-1 Hongo, Bunkyo-ku, Tokyo 113-8656, Japan
{\ttfamily\footnotesize \{r-ishikawa,\allowbreak k-murakami,\allowbreak konishi,\allowbreak hirai,\allowbreak t-hiraoka,\allowbreak arimura,\allowbreak k-kojima,\allowbreak k-okada\}@jsk.imi.i.u-tokyo.ac.jp}}%
\thanks{Digital Object Identifier (DOI): 10.1109/LRA.2026.3752382.}
}

\begin{document}

\maketitle

\AddToHookNext{shipout/foreground}{%
  \put(0,-771){\makebox[\paperwidth][c]{%
    \parbox{0.94\paperwidth}{\centering\scriptsize
      \textcopyright{} 2026 IEEE. Personal use of this material is permitted.
      Permission from IEEE must be obtained for all other uses, in any current or future media,
      including reprinting/republishing this material for advertising or promotional purposes,
      creating new collective works, for resale or redistribution to servers or lists,
      or reuse of any copyrighted component of this work in other works.}}}%
}

\begin{abstract}
\relax

\sourceblock{This letter proposes MANTA, a rideable mobile manipulator equipped with a hyper-redundant tail—a single-arm manipulator that can be shared across object manipulation, object transport, and mobility assistance.
Conventionally, these three capabilities have been addressed separately. However, integrating them into a single robot enables a wider range of activities and provides a number of practical advantages.
MANTA realizes three operational modes by utilizing the hyper-redundant tail not only as an actuated mechanism but also as a structural element, while sharing the same tail across all three functions.
In the manipulation mode, the robot can grasp objects of various sizes using either a tip-mounted gripper or a wrapping grasp.
In the transport mode, stable transport is achieved by adjusting the tail posture to match the cargo shape and securing the cargo.
In the mobility mode, the hyper-redundant tail is folded and used as a seat for a rider.
 This letter presents the design and development of MANTA and demonstrates through hardware experiments that all three operational modes can be successfully realized. 
}
\end{abstract}


\relax
\section{INTRODUCTION}

\sourceblock{\IEEEPARstart{I}{n} recent years, robot development has accelerated with the aim of replacing human labor and improving convenience in urban environments \cite{smart_city_review}. Urban environments encompass diverse people, objects and facilities, and accordingly require a wide variety of robotic services to support them. Furthermore, the demand for such services changes depending on factors such as time, location, and surrounding conditions. One approach to addressing such diverse and varying demands is to develop multifunctional robots that are not limited to a single purpose and can perform multiple roles.}

\sourceblock{However, the integration of multiple capabilities in urban robots has not progressed sufficiently. In particular, object manipulation, object transport, and mobility assistance have been widely studied as representative capabilities of urban robots \cite{robotic_services,smart_city_japan_korea}, yet they are often realized as robots specialized for individual applications, such as warehouse robots \cite{digit}, transport robots \cite{rivr_one}, and mobility robots \cite{segway}. Although several robots with multiple capabilities have been proposed, a robot that realizes all three capabilities within a single body structure and can seamlessly switch among the three roles has yet to be developed.}

\begin{figure}[t]
   \centering
   \includegraphics[width=1\columnwidth]{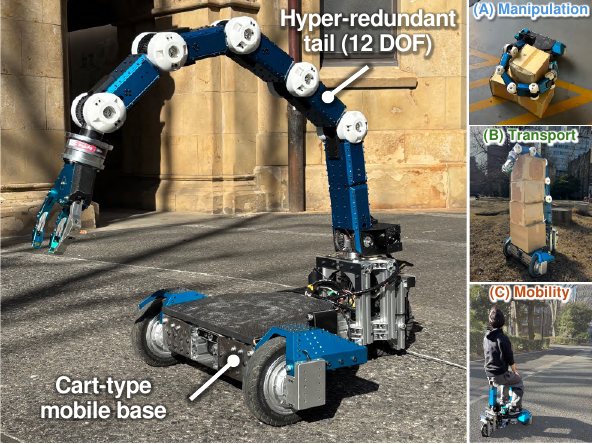}
    \vspace{-3mm}
    \caption{Overview of MANTA, a rideable mobile manipulator equipped with a 12-DoF tail mechanism. MANTA can operate in three modes: (A) Manipulation mode, (B) Transport mode, and (C) Mobility mode. }
    \label{figure:manta_overview}
      \vspace{-3mm}
\end{figure}

\sourceblock{In this letter, we propose MANTA, a rideable mobile manipulator that integrates object manipulation, object transport, and mobility assistance within a single body structure. The proposed robot is shown in \figref{figure:manta_overview}. The name MANTA stands for \textbf{M}ulti-role \textbf{A}daptive i\textbf{N}tegrated robot with \textbf{T}ail \textbf{A}rchitecture. The name is also inspired by the robot's manta ray–like shape.}

\begin{figure}[t]
   \centering
   \includegraphics[width=1\columnwidth]{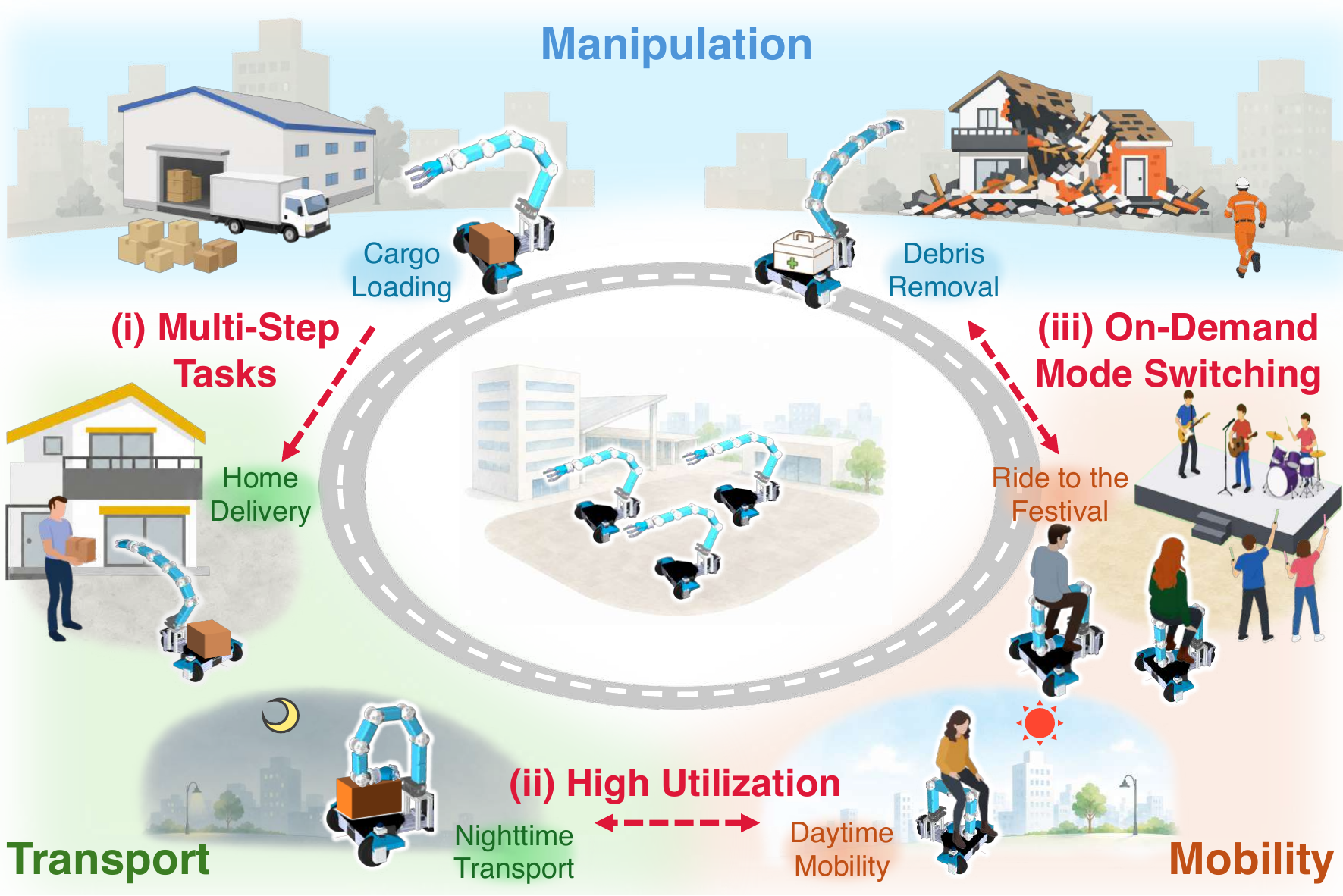}
   \vspace{-2mm}
    \caption{Concept of MANTA. MANTA’s three operational modes offer a number of advantages, including (i) execution of multi-step tasks, (ii) high utilization, and (iii) the ability to switch modes according to demand.}
    \label{figure:concept}
       \vspace{-7mm}
\end{figure}

\sourceblock{
By integrating these three capabilities, MANTA can provide three advantages: (i) execution of multi-step tasks by combining multiple capabilities, (ii) increased utilization through switching between different applications, and (iii) flexible role switching in response to changes in demand. As a specific example, \figref{figure:concept} illustrates an operational scenario in which multiple MANTA robots are deployed around a railway station. First, by sequentially using its object manipulation and object transport capabilities, MANTA can execute multi-step tasks such as loading parcels onto its own deck at a logistics hub adjacent to the station and directly delivering them to residential areas (\figref{figure:concept}(i)). Second, the same robot can be utilized for different purposes depending on the time of day; for example, it can provide mobility assistance between the station and residential areas during the daytime and be used for parcel delivery at night when the demand for mobility assistance decreases (\figref{figure:concept}(ii)). Furthermore, when mobility demand temporarily increases due to events held at nearby facilities, MANTA robots engaged in object manipulation or transport tasks can switch to mobility assistance and be redeployed to provide transportation from the station to the event venue (\figref{figure:concept}(iii)).
}

\sourceblock{
To realize the three capabilities within a single body structure, MANTA shares a hyper-redundant tail, a 12-DoF single-arm manipulator equipped with a gripper at its tip, across all three modes.  In the manipulation mode (\figref{figure:manta_overview}(A)), MANTA grasps objects with the gripper and can also grasp large objects by wrapping the tail around them.  In the transport mode (\figref{figure:manta_overview}(B)), the tail posture is adjusted to the shape of the cargo to support and secure it. In the mobility mode (\figref{figure:manta_overview}(C)), the tail is folded to form a seat that supports the rider.  A key feature of MANTA is that the hyper-redundant mechanism is utilized not only for actuated purposes such as object manipulation, but also for structural purposes such as securing cargo and forming a seat, thereby realizing all three operational modes with the same mechanism.
}

\sourceblock{The main contributions of this letter are as follows:
\begin{enumerate}
\item We propose a new robot concept that realizes object manipulation, object transport, and mobility assistance within a single body structure.

\item We identify a new use of a hyper-redundant mechanism: it can be employed not only for actuated uses such as object manipulation, but also for structural uses such as securing cargo and serving as a seat for a rider.

\item We design and develop the proposed robot, and validate through hardware experiments that it can operate in the manipulation mode, transport mode, and mobility mode.
\end{enumerate}

This letter is organized as follows. \secref{sec:related_work} reviews related work. \secref{sec:mode} describes the three operational modes of MANTA. \secref{sec:design} presents the design of MANTA. \secref{sec:experiment} reports hardware experiments validating MANTA's capabilities. \secref{sec:conclusion} concludes the letter.}

\relax
\section{RELATED WORK}\label{sec:related_work}

\sourceblock{In this section, we first review multi-service robots in urban environments and discuss the significance of capability integration. We then examine studies integrating object manipulation, object transport, and mobility assistance to clarify the position of this letter. Finally, we summarize body utilization in existing hyper-redundant and related robots and describe how the hyper-redundant mechanism is used in our approach.}

\begin{table}[h]
    \centering
    \caption{Comparison of Related Work Based on Three Target Capabilities and Single-Body Integration}
    \label{tab:related_works_comparison}
    \begin{tabular}{c c c c c}
      \toprule
      \multirow{2}{*}{\textbf{Work}} & \multicolumn{3}{c}{\textbf{Capabilities}} & \multirow{2}{*}{\textbf{Single body}} \\ 
      \cmidrule(lr){2-4} 
                                     & \textbf{Manip.} & \textbf{Transp.} & \begin{tabular}{@{}c@{}}\textbf{Mobility} \\ \textbf{Assistance}\end{tabular} & \\
      \midrule
      HuboQ \cite{huboq} & \xmark & \cmark & \cmark & \cmark \\
      WHILL \cite{whill} & \xmark & \cmark & \cmark & \cmark \\ 
      PerMMA \cite{permma} & \cmark & \xmark & \cmark & \cmark \\ 
      \citeet{Edwards}{wheelchair} & \cmark & \xmark & \cmark & \cmark \\ 
      \citeet{Stibinger}{manipulation_challenge} & \cmark & \cmark & \xmark & \cmark \\
      P-COORSA \cite{slide_manipulation} & \cmark & \cmark & \xmark & \cmark \\ 
      MiaPURE \cite{miapure} & \cmark & \cmark & \cmark & \xmark \\
      \textbf{This letter} & \textbf{\cmark} & \textbf{\cmark} & \textbf{\cmark} & \textbf{\cmark} \\
      \bottomrule
    \end{tabular}
    \vspace{-5mm}
  \end{table}

\subsection{Multifunctional Robots for Urban Services}
\sourceblock{
To address the diverse service demands in urban environments, studies have explored using a single robotic platform for multiple purposes. EDAG CityBot \cite{citybot} aims to provide services such as passenger transport, goods transport, and urban cleaning by combining a common mobile platform with task-specific modules. \citeet{Coretti Sanchez}{Coretti-Sanchez2026-cw} investigated multifunctional fleet operation in which the same vehicle is shared between passenger and goods transport and switches its role according to demand. \citeet{Bormann}{Bormann2015-fz} introduced an automatic tool-changing mechanism into Care-O-bot 3 and realized waste collection and floor cleaning using a single robot.

As these studies demonstrate, utilizing a single robot for multiple services is an important design approach for urban robots. 
}

\subsection{Single-Body Integration of Manipulation, Transport, and Mobility Assistance}

\sourceblock{
To clarify the position of this letter, we categorize representative prior studies that realize at least two of the three target capabilities—object manipulation, object transport, and mobility assistance—according to whether each capability is realized and whether the capabilities are integrated within a single body. We define single-body integration as realizing multiple capabilities without requiring module replacement. \tabref{tab:related_works_comparison} summarizes the results. 

Robots realizing object transport and mobility assistance include \cite{huboq} and \cite{whill}. HuboQ \cite{huboq} shares an arm-like mechanism between a cargo tray during autonomous operation and a handlebar when carrying a rider. Robots realizing object manipulation and mobility assistance include \cite{permma} and \cite{wheelchair}. PerMMA \cite{permma} integrates a wheelchair and robotic arm to enhance wheelchair users' manipulation capabilities. Robots realizing object manipulation and object transport include \cite{manipulation_challenge} and \cite{slide_manipulation}. \citeet{Stibinger}{manipulation_challenge} combine a commercial manipulator, mobile base, and cargo deck to manipulate and transport bricks in a construction task challenge. MiaPURE \cite{miapure} targets all three domains by swapping its top module, but therefore requires module replacement to switch among them. 

These robots are effective for their respective research objectives; however, none satisfies all four criteria considered in this letter. In contrast, MANTA shares a single hyper-redundant tail across the three modes, realizing object manipulation, object transport, and mobility assistance within a single body structure.
}

\subsection{Actuated and Structural Use of Hyper-redundant Mechanisms}

\sourceblock{
Most existing hyper-redundant robots primarily exploit their redundant bodies for actuated uses, including locomotion \cite{Takemori2018-aw}, manipulation \cite{Nakajima2020-ds}, and exploration in confined or hazardous environments \cite{super_dragon}. Whole-arm manipulation, in which the entire body is brought into contact with an object, has also been studied for many years \cite{Salisbury1988-dx,Jareanpon2011-du}, and MANTA similarly employs a wrapping grasp to handle large objects in the manipulation mode.
 
In contrast, modular and transformable robots provide examples of using joint degrees of freedom to change static body configurations. Roombots \cite{roombots} form furniture-like configurations through module rotation and reconnection, while the wheelchair-type robot by \citeet{Zhang}{transform_wheelchair} transforms from a wheelchair into a bed by changing its posture. In this letter, we introduce this structural use of the body into a hyper-redundant robot: the tail serves as an actuated manipulator in the manipulation mode and as a structural element forming a cargo-securing mechanism or a seat in the transport and mobility modes.
}
\relax
\section{THREE OPERATIONAL MODES OF MANTA}\label{sec:mode}

\begin{figure}[t!]
    \centering
    \includegraphics[width=1.0\columnwidth]{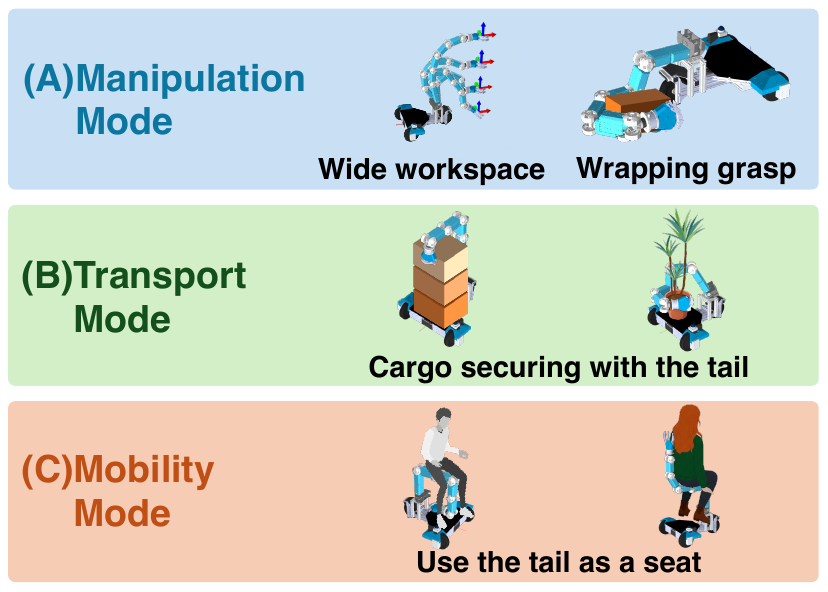}
    \caption{Three operational modes of MANTA. The same hyper-redundant tail is used in different postures to perform manipulation, secure cargo, and serve as a rider seat.}
    \label{figure:manta_configuration_and_mode}
  \end{figure}
  
\begin{figure}[t]
  \centering
    \includegraphics[width=0.8\columnwidth]{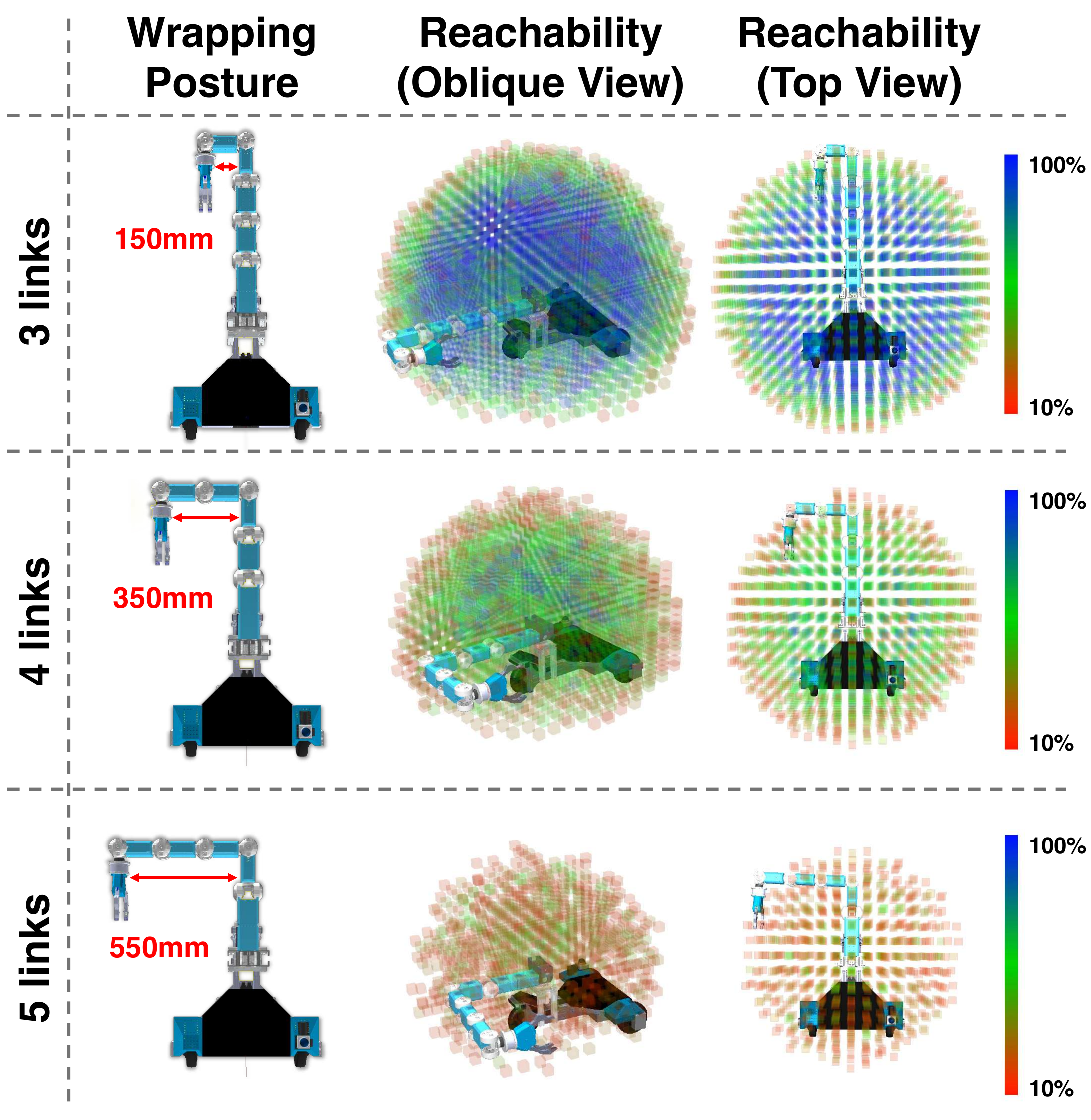}
    \caption{Three wrapping postures and their kinematic reachability are shown, with the evaluation frame at the center of the space enclosed by the wrapping links. Space was discretized into 0.1 m cubes, with IK success rates computed from 10 random frame directions per cube. A prioritized Levenberg–Marquardt-type iterative solver was used, with tolerances of 0.01 m for position and 0.01 rad for alignment of the frame z-axis, while rotation about this axis was unconstrained. Only joint limits were considered, excluding torque limits and geometric interference. Stability required the whole-body center of mass to project within the wheel support polygon.}
    \label{figure:wrapping_cut}
    \vspace{-3mm}
\end{figure}

\begin{figure}[t]
  \centering
    \includegraphics[width=0.7\columnwidth]{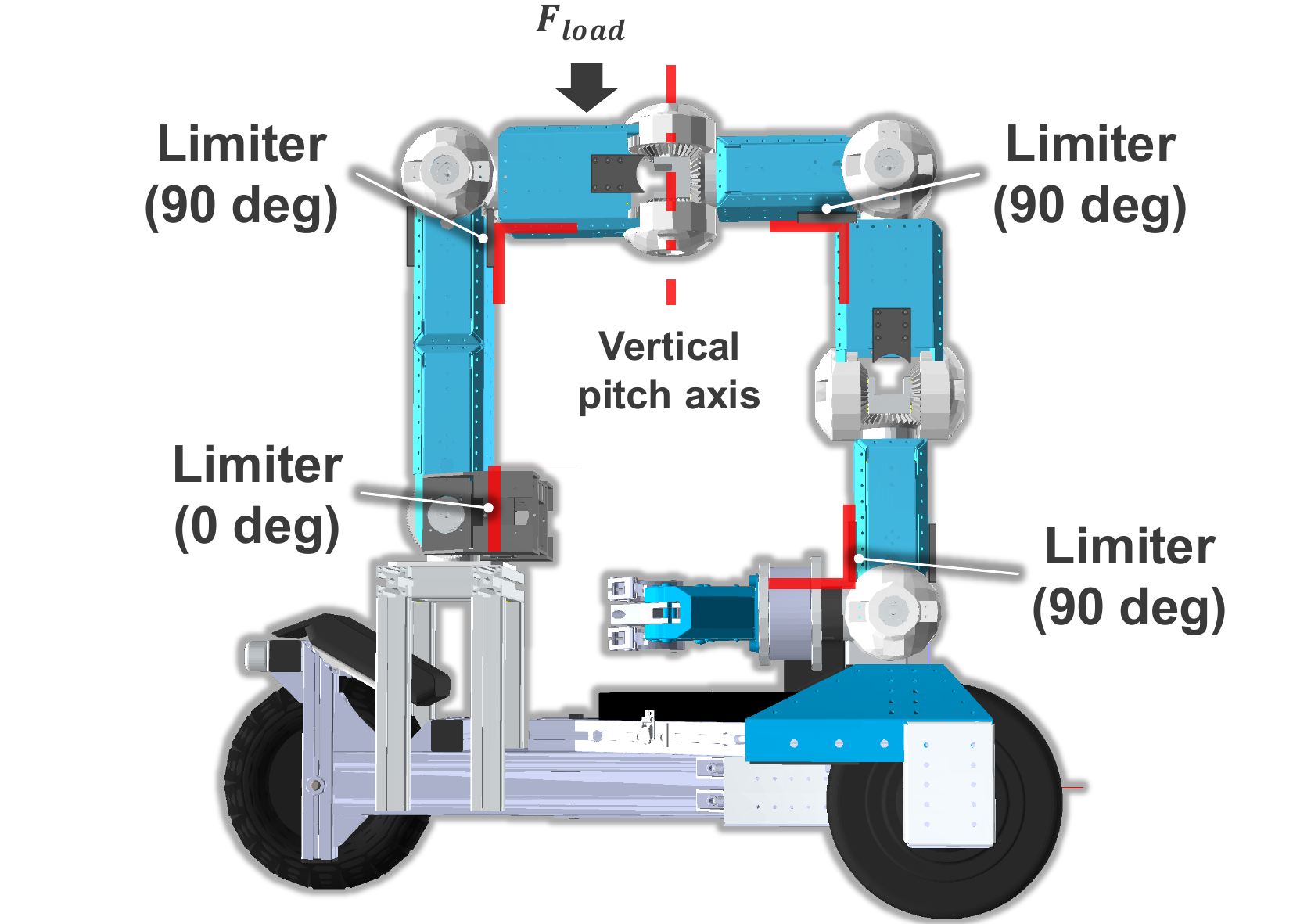}
    \caption{Example of a seating posture. The loads applied to the 1st, 2nd, 4th, and 6th pitch joints are mechanically supported by joint limiters. For the 3rd pitch axis, where the joint limiter cannot be utilized due to its angle, the human payload is structurally supported by orienting the pitch axis vertically.}
    \label{figure:manta_chair}
    \vspace{-5mm}
\end{figure}

\sourceblock{As shown in \figref{figure:manta_overview}, MANTA consists of a cart-type mobile base and a hyper-redundant tail, and realizes three operational modes within a single body structure by sharing the tail across the three modes. During operation, MANTA is in one of these three modes at a time, depending on the intended use. This section describes the three operational modes.}

\subsection{Manipulation Mode}
\sourceblock{
As shown in \figref{figure:manta_configuration_and_mode}(A), MANTA achieves a wide workspace by leveraging its redundancy for flexible posture generation. The tail has a total length of 1.5 m and reaches 1.8 m, allowing operation in human-scale environments. The gripper can grasp objects up to 150 mm in width, while larger objects can be handled by a wrapping grasp. As illustrated in \figref{figure:wrapping_cut}, MANTA forms different wrapping postures using three, four, or five distal links according to the object width. Using more links for wrapping enables MANTA to accommodate larger objects. However, because the joints assigned to the wrapping posture are constrained by the object geometry, fewer joints remain available to position the wrapping section, reducing the reachable region. Even for an object 550 mm in width, MANTA retains a limited region in which a wrapping posture can be generated.
}

\subsection{Transport Mode}
\sourceblock{
In transport tasks, cargo varies widely in quantity, size, and shape, and robots may need to handle unstable stacks or irregularly shaped items. MANTA can transport such items by using its hyper-redundant tail as a cargo-securing mechanism. This enables cargo to be secured without human intervention and, compared with passive securing methods such as straps, offers the potential to adjust the securing position and force according to the cargo posture and balance during travel. \figref{figure:manta_configuration_and_mode}(B) shows an example of a cargo-securing posture. For instance, the tail can press stacked cargo from above or, when overhead securing is difficult, be positioned to enclose the cargo.
}

\subsection{Mobility Mode}
\sourceblock{
In the mobility mode, the hyper-redundant tail is used as a seat. However, supporting human body weight solely with motor torque would lead to insufficient torque and increased energy consumption. To address this issue, we equip the tail with two types of joint limiters: a 0-degree limiter at the root pitch joint and 90-degree limiters at the other pitch joints. These limiters enable mechanical support, allowing the human load to be supported efficiently. An example seating posture is shown in \figref{figure:manta_chair}. The loads applied to the 1st, 2nd, 4th, and 6th pitch joints are mechanically supported by the joint limiters. In addition, for the 3rd pitch joint, where the limiter cannot be used at the required angle, the robot supports the human load structurally by orienting the pitch axis perpendicular to the ground. The seating posture can be maintained even when the servos are turned off. Hardware validation confirmed that the seating posture could support a 120 kg load under the static condition.
}

\relax
\section{DESIGN OF MANTA}\label{sec:design}

\begin{table}[t!]
  \centering
  \caption{Physical parameters of MANTA}
  \label{table:manta_parameters}
  \begin{tabular}{lll} \toprule
    Category & Parameter & Value \\ \midrule
    \textbf{Dimension}
             & Overall height & \SI{1.8}{\meter} \\
             & Tail length & \SI{1.5}{\meter} \\
             & Front track & \SI{570}{\milli\meter} \\
             & Wheelbase & \SI{580}{\milli\meter} \\
             & Wheel radius & \SI{100}{\milli\meter} \\ \midrule
    \textbf{Mass}
             & Total & \SI{50}{\kilogram} \\
             & Tail & \SI{15}{\kilogram} \\
             & Base  & \SI{35}{\kilogram} \\ \midrule
    \textbf{Tested load}
            & Base travel & $\geq \SI{160}{\kilogram}$ \\
            & Tail seating (static) & $\geq \SI{120}{\kilogram}$ \\
            & Tail lifting (momentary) & $ \SI{3.75}{\kilogram}$ \\ \midrule
    \textbf{Range}
             & Pitch joint (root)  & \SIrange{0}{90}{deg} \\
             & Pitch joint (others) & \SIrange{-90}{90}{deg} \\
             & Yaw joint & \SIrange{-180}{180}{deg} \\
    \midrule
    \textbf{Joint Torque}
             & Rated torque & \SI{32}{\newton\meter} \\
             & Rated torque (double-motor) & \SI{64}{\newton\meter} \\
             & Peak torque & \SI{96}{\newton\meter} \\
             & Peak torque (double-motor) & \SI{192}{\newton\meter} \\ \bottomrule
  \end{tabular}
\end{table}

\begin{figure}[t!]
    \centering
    \vspace{-2mm}
    \includegraphics[width=1.0\columnwidth]{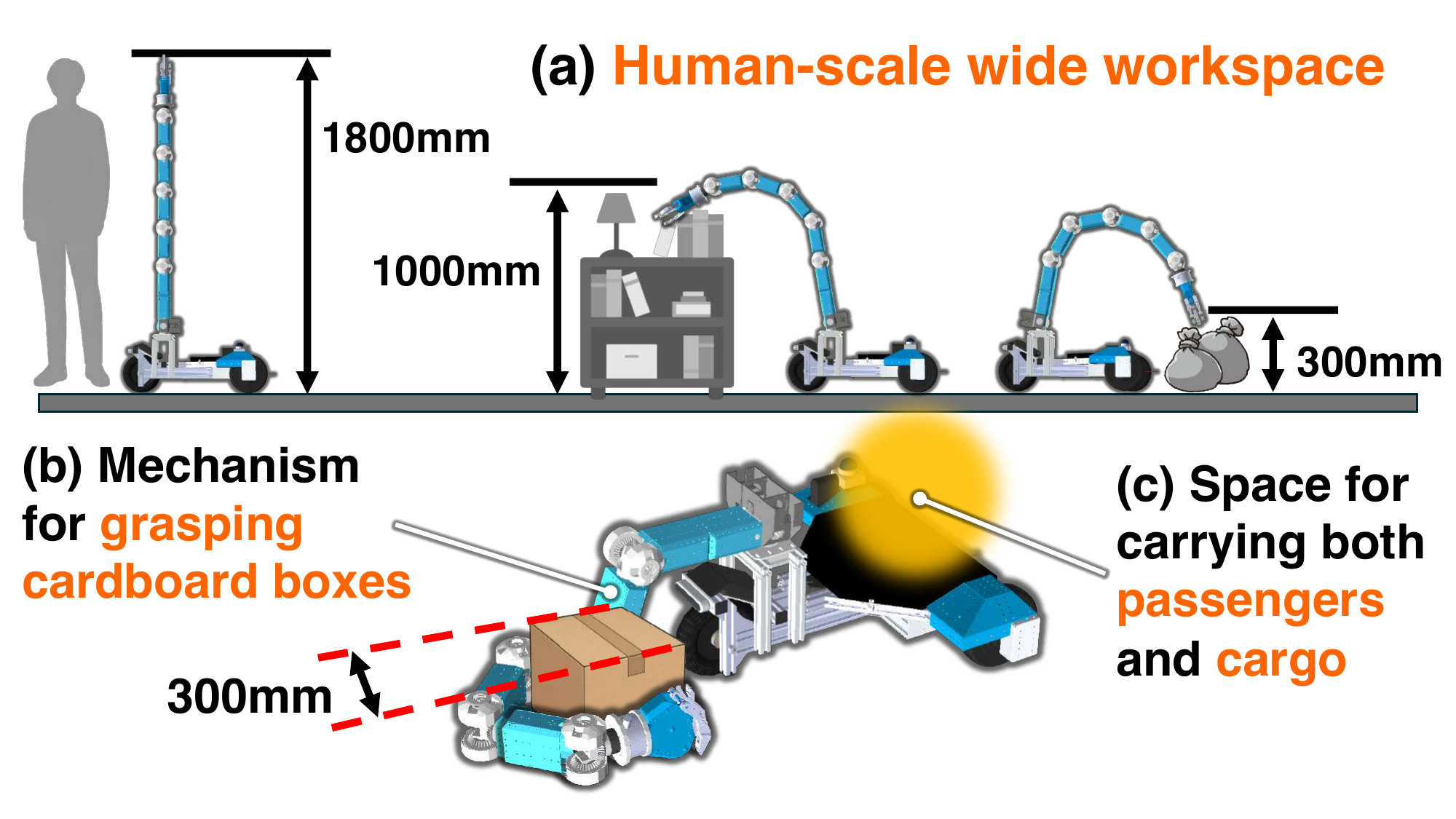}
    \vspace{-7mm}
    \caption{Design requirements for MANTA. MANTA was designed based on three functional requirements: (a) workspace comparable to that of a human, (b) a mechanism capable of grasping standard-size cardboard boxes, and (c) space for carrying people and objects.}
    \label{figure:design_concept}
    \vspace{-3mm}
\end{figure}

\begin{figure}[t!]
  \centering
    \includegraphics[width=0.9\columnwidth]{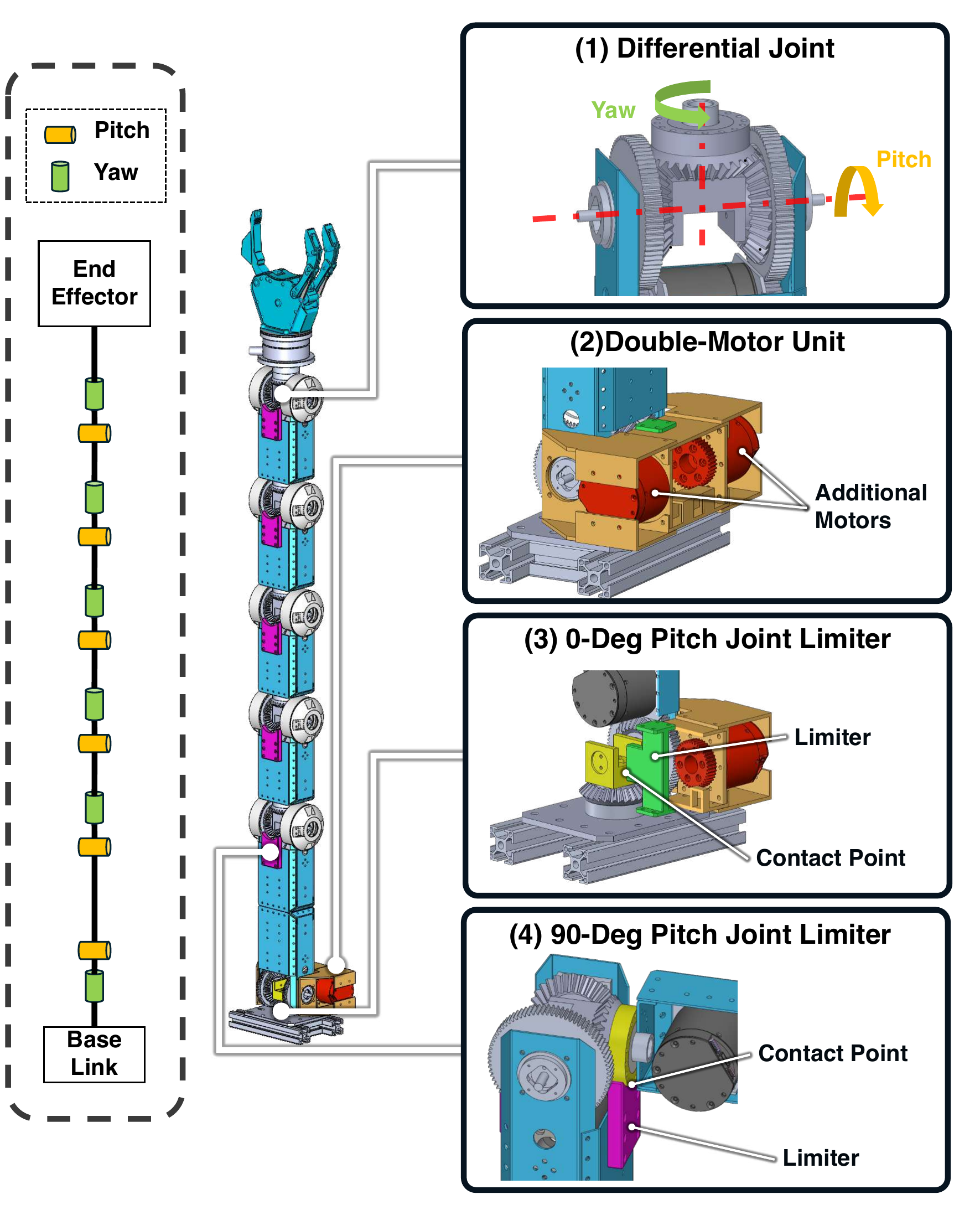}
    \caption{Overview of the hyper-redundant tail. To support its own weight, the hyper-redundant tail features (1) a differential joint mechanism and (2) a double-motor unit. Furthermore, for mechanical load support, it is equipped with two types of joint limiters: (3) a 0-degree pitch joint limiter and (4) 90-degree pitch joint limiters.}
    \label{figure:tail_overview}
  \end{figure}

\sourceblock{In this section, we describe the design of MANTA. \tabref{table:manta_parameters} summarizes the main physical parameters of MANTA.}

\subsection{Design Requirements and Body Configuration}
\sourceblock{
To determine the size and body configuration of MANTA, the following design requirements were defined:
\begin{enumerate}
\renewcommand{\labelenumi}{(\alph{enumi})}
\item It should have a wide workspace comparable to that of a human.
\item It should be able to grasp standard-sized cardboard boxes.
\item It should be able to carry both objects and a person.
\end{enumerate}
\figref{figure:design_concept} illustrates these design requirements.

To satisfy requirement (b), we considered a dual-arm configuration that encloses an object with both arms and a single-arm configuration that performs a wrapping grasp. To secure the workspace required in (a), we adopted the single-arm configuration with a long reach. The tail length was determined so that its maximum reachable height would be approximately 1.8 m, which is close to human height. As shown in \figref{figure:design_concept}(b), the tail was designed with six links to wrap around a cardboard box 300 mm in width.

To satisfy requirement (c), we adopted a wheeled mobile mechanism suitable for supporting heavy loads and efficient locomotion. Hardware validation confirmed that the robot could travel with a 160 kg load. The mobile base combines driven wheels with an omni-wheel for high maneuverability. A three-wheel configuration was adopted to keep all wheels in contact with the ground without suspension. The mass of the mobile base was determined to be 35 kg so that the robot would not tip over even when the tail was fully extended.
}

\subsection{Design of Hyper-redundant Tail}
\sourceblock{
\figref{figure:tail_overview} provides an overview of the hyper-redundant tail. In general, hyper-redundant mechanisms are typically long and therefore tend to suffer from insufficient torque to support their own weight. In this letter, we address this issue by (1) adopting differential joints and (2) equipping the root joint with a double-motor unit. In addition, as described in \secref{sec:mode}, the hyper-redundant tail is equipped with (3) a 0-degree pitch limiter and (4) 90-degree pitch limiters to mechanically support human body weight.
}

\subsubsection{Differential Joints}
\sourceblock{
The hyper-redundant tail consists of six serially connected units. As shown in \figref{figure:tail_overview}(1), each unit features a two-motor differential joint providing yaw and pitch motion. Each motor incorporates a 36:1 reduction gear, and its output is further reduced by 2:1 before being transmitted to the differential mechanism consisting of three identical bevel gears. The 2:1 reduction and differential mechanism together provide four times the torque of a single motor at each joint, sufficient for self-support.
}

\subsubsection{Double-Motor Unit}
\sourceblock{
The root joint experiences the highest load in the hyper-redundant tail. As shown in \figref{figure:tail_overview}(2), a double-motor unit is installed at the root differential joint to double its output torque and provide the torque required for self-weight support.
}

\subsubsection{0-Degree Pitch Joint Limiter}
\sourceblock{
As shown in \figref{figure:tail_overview}(3), the root pitch joint is equipped with a 0-degree pitch joint limiter integrated into the double-motor unit, facilitating posture holding with the root link upright. As listed in \tabref{table:manta_parameters}, the limiter restricts the root pitch joint to 0--90 degrees; however, the tail can also extend in the opposite direction by rotating the yaw axis.
}

\subsubsection{90-Degree Pitch Joint Limiters}
\sourceblock{
\figref{figure:tail_overview}(4) shows the 90-degree pitch joint limiters mounted on both sides of each non-root pitch joint. As listed in \tabref{table:manta_parameters}, these limiters define the motion range of the non-root pitch joints as \(-90\) to \(+90\) degrees.
}

\subsection{Design of Mobile Base}
\sourceblock{
MANTA adopts a three-wheel mobile base consisting of two front driven wheels with in-wheel motors and one passive rear omni-wheel. The driven wheels are equipped with an emergency stop button, allowing the robot to be safely stopped in an emergency.

The shape and dimensions of the mobile base were designed with reference to the Toyota C+walk T \cite{cwalk_t}, a standing-type mobility vehicle. The base has a thin and low-profile structure to provide a floor area for carrying people and objects while allowing a person to get on and off easily. The main dimensions are listed in \tabref{table:manta_parameters}. The mobile base can be operated either using a gamepad or by executing a predefined program.

Conventional mobile manipulators such as Fetch \cite{fetch} and HSR \cite{hsr} often employ a vertically extended torso structure to secure the arm workspace. In contrast, MANTA can secure its workspace using the long-reach tail mechanism, allowing the base shape to prioritize cargo capacity and rideability.
}
\relax
\section{EXPERIMENTS}\label{sec:experiment}

\begin{figure*}[t!]
    \centering
    \includegraphics[width=1.9\columnwidth]{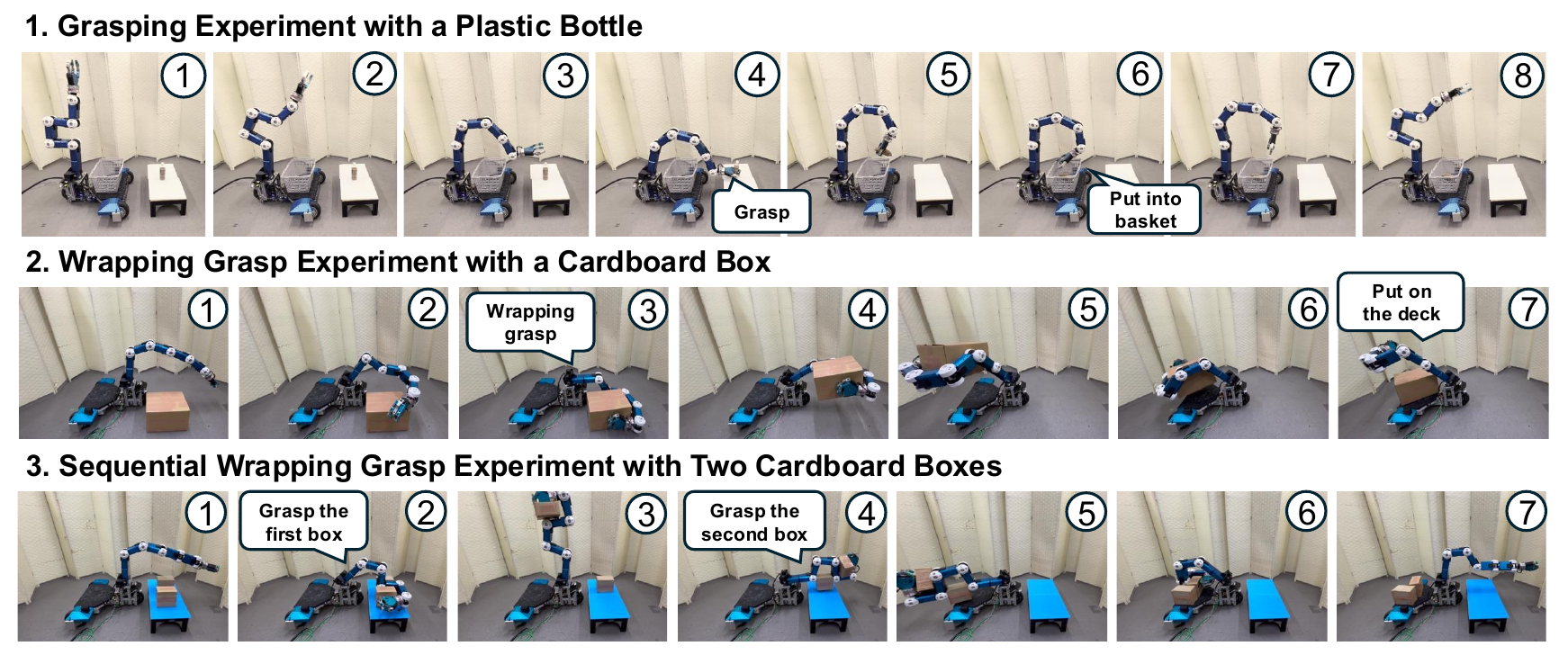}
        \vspace{-5mm}
        \caption{Three types of grasping experiments. In Experiment 1, a plastic bottle was grasped using the gripper. In Experiment 2, a cardboard box measuring 280 mm in width, 390 mm in depth, and 250 mm in height was grasped using a wrapping grasp. In Experiment 3, two small cardboard boxes measuring 100 mm in width, 200 mm in depth, and 200 mm in height were sequentially grasped and loaded onto the deck.}
    \label{figure:manipulation_experiments}
\end{figure*}

\begin{figure}
  \centering
    \includegraphics[width=0.95\columnwidth]{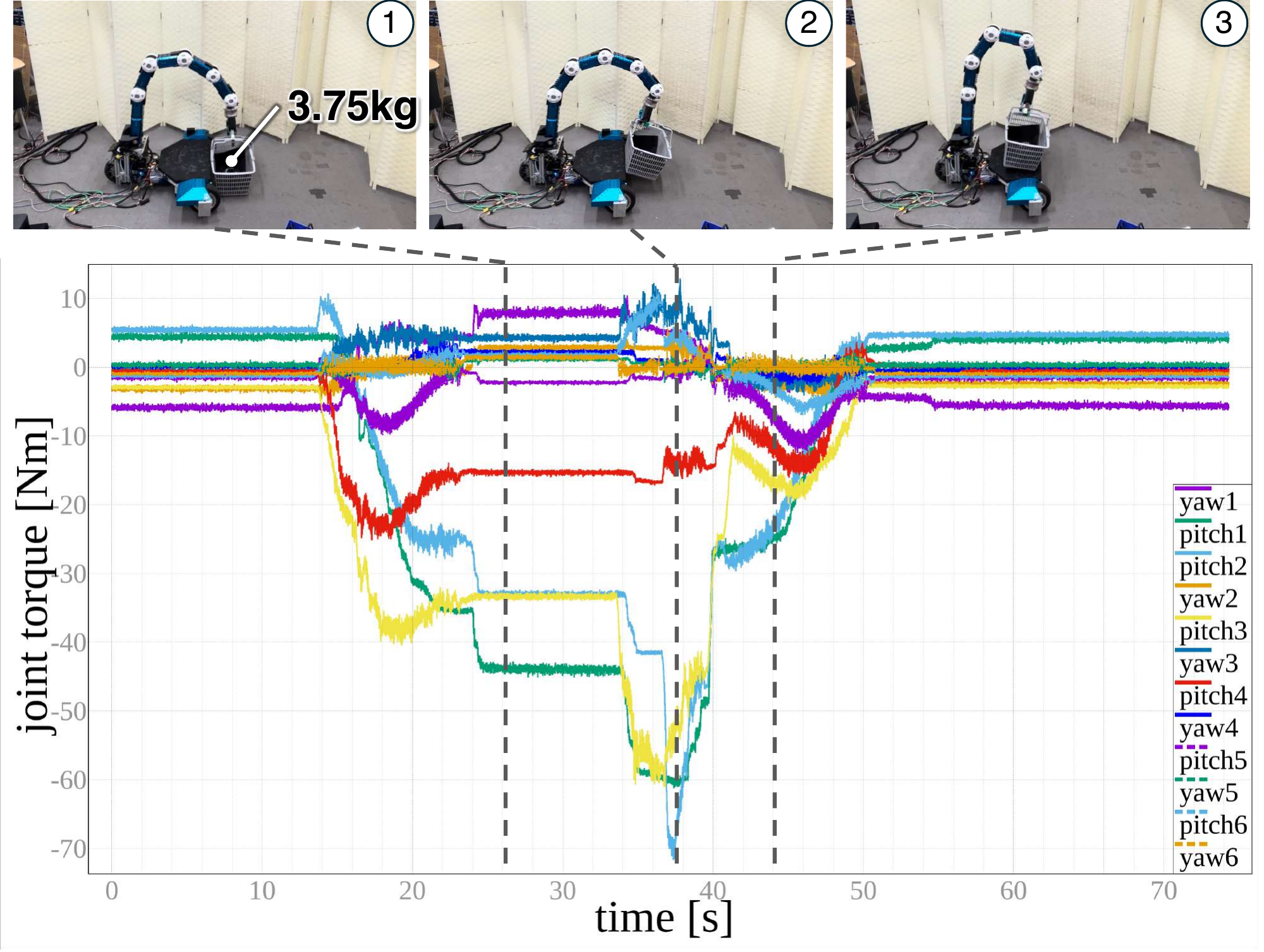}
    \caption{Lifting experiment with a 3.75 kg weight. The joint torque estimated from motor torque feedback peaked at 72 Nm at the second pitch joint.}
    \label{figure:tail_payload}
  \end{figure}

\begin{figure}[t]
  \centering
  \includegraphics[width=1.0\columnwidth]{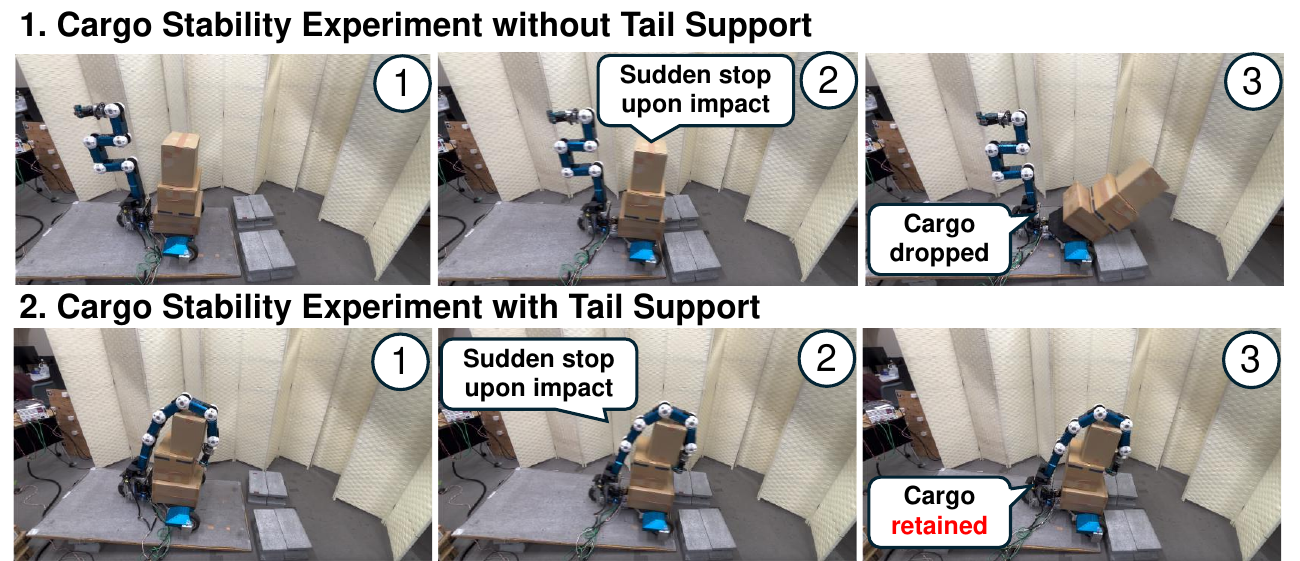}
      \vspace{-3mm}
    \caption{Experiments comparing cargo stability with and without tail support. In Experiment 1, without tail support, the cargo collapsed forward in many cases, whereas in Experiment 2, where the cargo was supported by the tail, the cargo remained in place in all cases.}
    \label{figure:transport_experiments}
\end{figure}

\sourceblock{
To verify that MANTA can realize the three operational modes, we conducted hardware experiments corresponding to each mode, as well as an integrated experiment combining multiple modes.
\begin{enumerate}
\renewcommand{\labelenumi}{(\Alph{enumi})}
\item To verify the mechanical feasibility of object grasping with MANTA, we conducted three object grasping experiments using the hyper-redundant tail with objects of various sizes and quantities. In addition, to investigate how heavy an object MANTA can lift, we conducted a weight lifting experiment.
\item In the object transport mode, to show that the hyper-redundant tail contributes to stable cargo transport, we conducted a comparative experiment on cargo stability with and without tail support.
\item To show that MANTA can operate as a mobility robot, we conducted a driving experiment with a rider supported by the tail used as a seat. In addition, we recorded the torque exerted by each tail joint during the driving experiment to verify whether the seating posture functioned effectively.
\item To demonstrate the feasibility of the MANTA concept of executing multi-step tasks by combining multiple capabilities, we conducted an integrated experiment in which object manipulation and object transport were performed sequentially.
\end{enumerate}
}

\subsection{Object Manipulation Experiments}
\subsubsection{Object Grasping Experiments}
\sourceblock{
We conducted three object grasping experiments using the gripper and a wrapping grasp. In these experiments, the motions were executed by replaying predefined sequences of joint angles that had been manually designed in advance. The tail was operated under position control without explicit force control during grasping.
}

\begingroup
\leftskip=2em
\textit{i) Grasping Experiment with a Plastic Bottle:}
\sourceblock{\figref{figure:manipulation_experiments}(1) shows the experimental sequence. Starting from an initial posture, MANTA changed its posture to approach a plastic bottle measuring 70 mm in width, 210 mm in height, and 320 g in mass placed on a table, and grasped it with the gripper. It then lifted the bottle, transported it to a basket placed on the deck of the mobile base, and successfully released the bottle into the basket. This experiment was conducted five times, and the grasp was successful in all five trials.}

\textit{ii) Wrapping Grasp Experiment with a Cardboard Box:}

\sourceblock{\figref{figure:manipulation_experiments}(2) shows the experimental sequence. The cardboard box used in this experiment was a standard size commonly used in logistics, measuring 280 mm (W) $\times$ 390 mm (D) $\times$ 250 mm (H) and weighing 490 g. MANTA performed a wrapping grasp on the box placed on the floor using the distal four links of the tail, including the hand link. It then lifted the box and successfully loaded it onto the deck of the mobile base. This experiment was conducted five times and succeeded in four trials. In the failed trial, the cardboard box fell to the ground while being transported toward the mobile base after being lifted.}

\textit{iii) Sequential Wrapping Grasp Experiment with Two Cardboard Boxes:}

\sourceblock{\figref{figure:manipulation_experiments}(3) shows the experimental sequence. Two small cardboard boxes, each measuring 100~mm (W) $\times$ 200~mm (D) $\times$ 200~mm (H) and weighing 110 g, were placed on a table. MANTA first performed a wrapping grasp on the first box using the distal three links of the tail, including the hand link, and lifted it. It then changed its posture and grasped the second box using three links in the middle section of the tail. Finally, while holding both boxes, MANTA moved the tail over the deck of the mobile base and successfully loaded the two boxes sequentially.}

\par
\endgroup

\subsubsection{Weight Lifting Experiment}
\sourceblock{
\figref{figure:tail_payload} shows the experimental sequence and the joint torque profiles. The results confirmed that MANTA could momentarily lift an object weighing 3.75 kg and place it onto the base. This value represents the experimentally verified lifting capability for this operation rather than the rated payload of the tail. In contrast, when lifting a 5 kg object, the motor temperature increased and triggered the servo's thermal protection, causing the servo to shut down before the object could be lifted.  
}

\subsection{Object Transport Experiments}

\sourceblock{
In this experiment, we compared cargo stability during an abrupt stop with and without tail support. \figref{figure:transport_experiments} shows the experimental setup. Three cardboard boxes were loaded on the deck, resulting in a total cargo height of 850 mm and a total mass of 1.5 kg. The center of mass of the cargo was located approximately at the center of the three stacked boxes, both horizontally and vertically. The two comparison conditions were: (i) without tail support (\figref{figure:transport_experiments}-1) and (ii) with the cargo secured from above by the tail (\figref{figure:transport_experiments}-2). In condition (ii), the tail only maintained its posture while in contact with the cargo and did not apply any preload to press the cargo down.

For each trial, MANTA was placed on a downhill slope with an inclination of approximately 5 degrees and driven at an encoder-measured speed of approximately 0.4 m/s using a predefined program to maintain consistent experimental conditions across trials. The robot was then brought to an abrupt stop by colliding with a fixed obstacle placed in its path, and the cargo condition after the stop was recorded. The results showed that, without tail support, the cargo collapsed in 14 of the 16 trials, whereas with tail support, the cargo remained in place in all 16 trials. The peak longitudinal acceleration during the impact, calculated from the wheel encoder measurements, was approximately $-7.8~\mathrm{m/s^2}$.
}

\begin{figure}[t!]
  \centering
         \vspace{-2mm}
    \includegraphics[width=1.0\columnwidth]{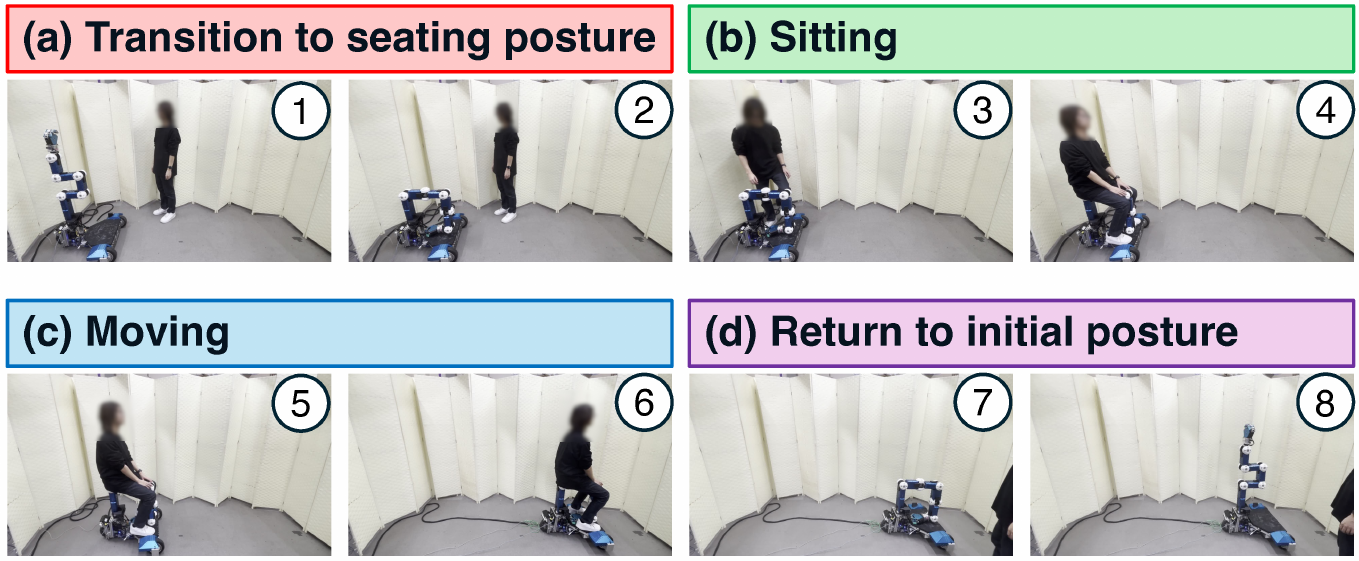}
    \vspace{-2mm}
    \caption{Experiment demonstrating locomotion while supporting a 60-kg rider, using the tail as a seat.}
    \label{figure:mobility_experiment_fig}
    \vspace{-4mm}
\end{figure}

\subsection{Mobility Experiment}
 \begin{figure}[t]
    \centering
    \includegraphics[width=1\columnwidth]{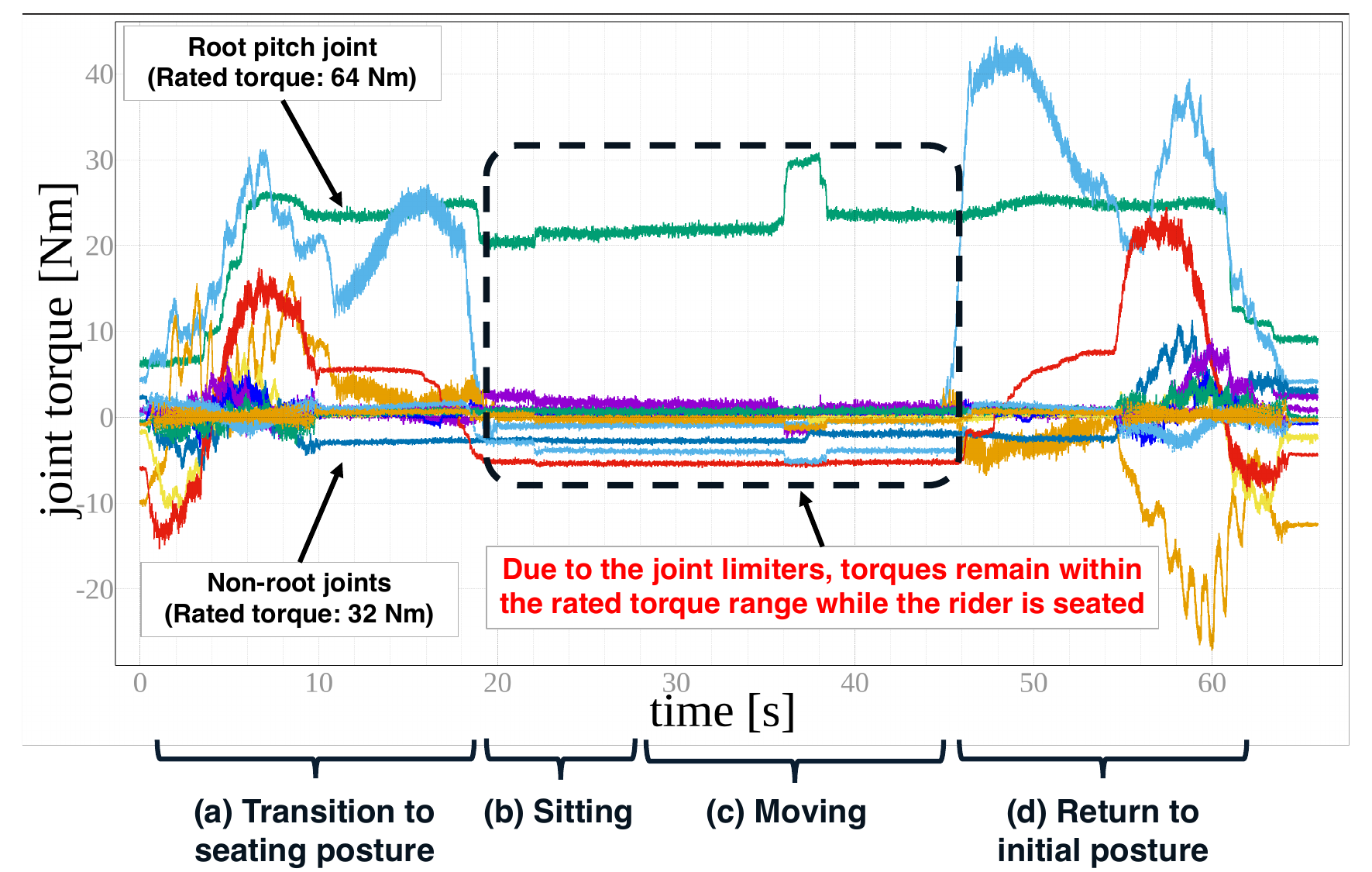}
    \caption{Joint torque profiles during the mobility experiment. Joint torques were estimated from motor torque feedback considering the gear ratio and differential mechanism.}
    \label{figure:mobility_experiment_graph}
        \vspace{-3mm}
\end{figure}

\sourceblock{
The experimental sequence is shown in \figref{figure:mobility_experiment_fig}. The experiment was conducted on a flat floor with a rider weighing approximately 60~kg. The robot was operated by an external operator using predefined programs. The procedure was as follows: (a) the robot transitioned from the initial posture to the seating posture; (b) the rider straddled the tail and sat on it while holding the front part of the seat between the legs for stability; (c) the robot moved at approximately 0.2 m/s while carrying the rider, with the speed limited for safety; and (d) the rider dismounted, and the robot returned to the initial posture. The experiment was conducted three times and succeeded in all three trials.

To use the tail as a seat, the joint limiters were utilized to mechanically support the rider's weight. To evaluate the effectiveness of this mechanical load support, we recorded the torques of all joints during the mobility experiment. As illustrated in \figref{figure:mobility_experiment_graph}, the torques at all joints remained almost unchanged before and after the rider sat on the tail, indicating that the rider's load was mechanically supported by the joint limiters. Owing to the joint limiters and the vertical orientation of the 3rd pitch joint axis, the torques at the 2nd to 6th pitch joints were kept below 6 Nm. In addition, the 0-degree pitch joint limiter kept the torque at the root pitch joint around 25~Nm, also within the rated torque range. Overall, these results confirm that the joint limiters mechanically support the rider’s load, enabling the tail to serve as a seat for a human rider.
}

\subsection{Integrated Experiment}
 \begin{figure}[t]
    \centering
    \includegraphics[width=1\columnwidth]{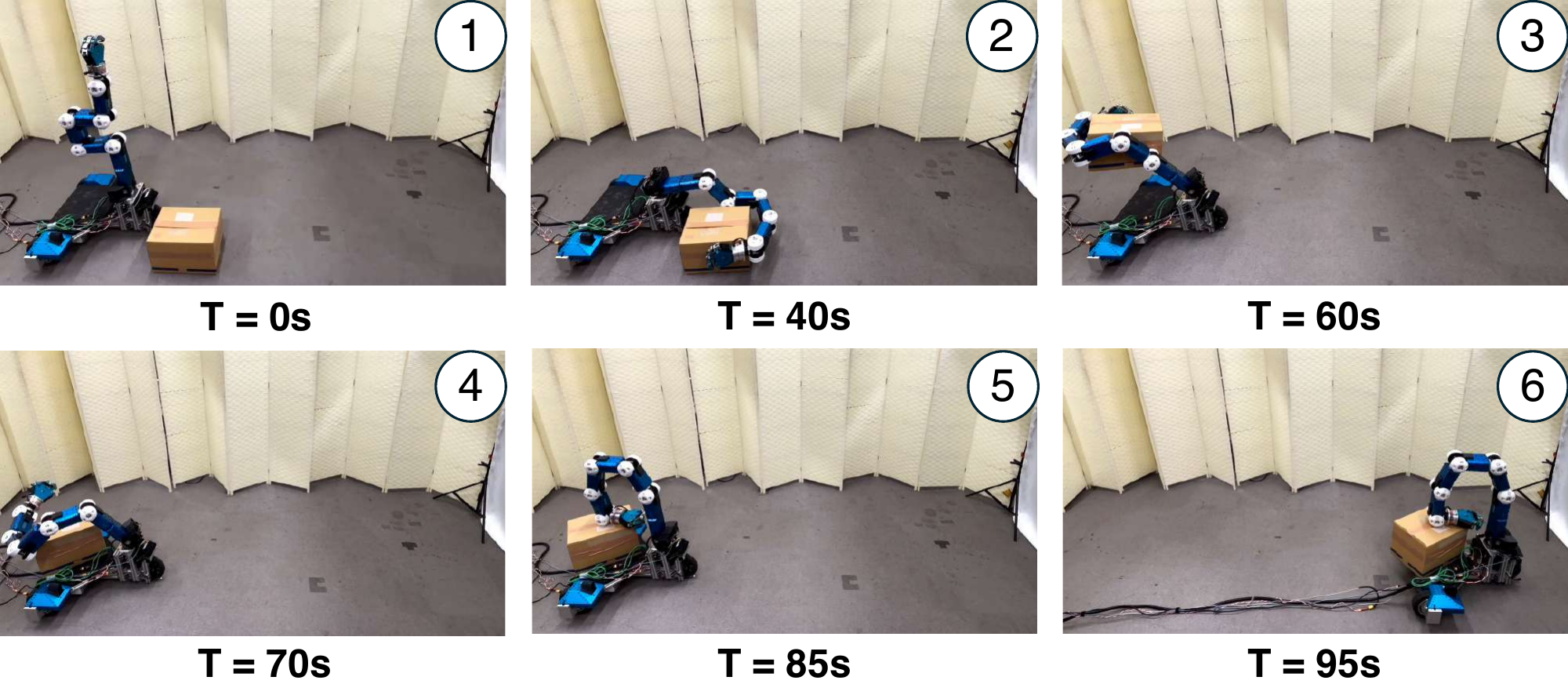}
    \caption{Integrated experiment combining manipulation and transport. MANTA grasped and loaded a cardboard box, switched to a cargo-securing posture, and transported it.}
    \label{figure:integrated_experiment}
        \vspace{-3mm}
\end{figure}

\sourceblock{
The experimental sequence is shown in \figref{figure:integrated_experiment}. The experiment was conducted by executing a predefined sequence of joint angles manually designed in advance, and no human intervention was required during the experiment. The cardboard box measured 280 mm (W) $\times$ 390 mm (D) $\times$ 250 mm (H) and weighed 450 g. 

First, MANTA grasped the box and loaded it onto the deck in approximately 70 s. It then changed the tail posture over approximately 15 s to secure the loaded box from above. Finally, the mobile base transported the box at approximately 0.3 m/s. The experiment was repeated three times, and all three trials were successful. These results demonstrate that MANTA can combine its object manipulation and object transport capabilities to execute a multi-step task.
}

\relax
\section{CONCLUSION}\label{sec:conclusion}
\sourceblock{
In this letter, we designed and developed MANTA, a rideable mobile manipulator equipped with a hyper-redundant tail to integrate the capabilities of object manipulation, object transport, and mobility assistance within a single body structure.

To realize these three operational modes, MANTA utilizes the hyper-redundant tail for both actuated and structural purposes. In addition to actuated uses such as object manipulation, which are typical of conventional hyper-redundant robots, MANTA changes and maintains the shape of the tail to secure cargo during transport and to form a load-bearing seat during mobility assistance. This unified use of the tail enables all three modes to be realized within a single body structure.

To verify that MANTA can realize three operational modes, namely object manipulation, object transport, and mobility assistance, we conducted hardware experiments corresponding to each mode. In the object manipulation experiments, MANTA grasped objects ranging from 70 mm to 280 mm in width, sequentially grasped and loaded two cardboard boxes, and lifted a 3.75 kg weight. In the object transport experiment, we confirmed that, when transporting three stacked cardboard boxes, the hyper-redundant tail functioned as a structural support that prevented cargo collapse during an abrupt stop. In the mobility experiment, MANTA moved while carrying a 60 kg rider. The joint limiters provided mechanical load support, and the resulting joint torques remained within their rated torque range. These experiments demonstrate that MANTA can realize all three capabilities within a single body structure.

Furthermore, to evaluate the feasibility of executing multi-step tasks by combining capabilities, we conducted an integrated experiment in which grasping, loading, securing, and transport were performed sequentially. The results demonstrated that MANTA can execute multi-step tasks while switching between object manipulation and object transport.

Future work includes implementing object grasping and mode switching based on environmental perception, as well as investigating battery runtime and validating driving safety toward outdoor experiments.
}

\addtolength{\textheight}{-0cm}

\bibliographystyle{IEEEtran}
\bibliography{main}

\end{document}